\documentclass[lettersize, journal]{IEEEtran} 
\usepackage{amssymb}
\usepackage{amsmath,amsfonts}
\usepackage{algorithmic}
\usepackage{algorithm}
\usepackage{array}
\usepackage[caption=false,font=normalsize,labelfont=sf,textfont=sf]{subfig}
\usepackage{textcomp}
\usepackage{stfloats}
\usepackage{url}
\usepackage{verbatim}
\usepackage{graphicx}
\usepackage{cite}
\usepackage{multirow}
\usepackage{booktabs}
\usepackage{hyperref}
\usepackage{xcolor}

\title{
Persistent Belief Filtering for Proprioceptive Humanoid Locomotion over Structured Terrain
}

\author{Seokju Lee$^1$, Jeonghyeok Lim$^1$, Jeongtae Lee$^1$, Byungwook Lee$^1$, Dongil Park$^{2,\dagger}$, and Kyung-Soo Kim$^{1,\dagger}$
\thanks{This work was supported by R\&D Project of Korea Institute of Machinery and Materials (No. NK261A). \textit{(Corresponding author: Kyung-Soo Kim and Dongil Park)}}
\thanks{$^{1}$Seokju Lee, Jeonghyeok Lim, Jeongtae Lee, Byungwook Lee, Kyung-Soo Kim are with the Mechatronics, Systems and Control Lab (MSC Lab), Department of Mechanical Engineering, Korea Advanced Institute of Science and Technology (KAIST), Yuseong-gu, Daejeon 34141, Republic of Korea (e-mail: \{dltjrwn0322, henricus0973, us03316, bwlee605, kyungsookim\}@kaist.ac.kr)}
\thanks{$^{2}$Dongil Park is with the Advanced Robotics Research Center, Korea Institute of Machinery \& Materials (KIMM), Daejeon 34103, Republic of Korea. (e-mail: parkstar@kimm.re.kr)}
\thanks{Paper website: \url{https://seokju-lee.github.io/pbf}}}%

\begin{document}

\maketitle
\thispagestyle{empty}
\pagestyle{empty}

\begin{abstract}
This letter proposes Persistent Belief Filtering (PBF) for humanoid locomotion over structured terrains, such as regular staircases and continuous slopes, without relying on exteroceptive sensors. Existing proprioceptive locomotion methods leverage observation histories to infer terrain information but do not explicitly maintain spatially aligned terrain estimates across successive robot motions. Inspired by how humans infer terrain structure through repeated physical interactions when walking without visual feedback, PBF estimates current terrain information from a short proprioceptive history and recursively updates a persistent terrain belief by integrating current estimates with previously accumulated information. It also estimates confidence based on the temporal shape consistency of the persistent terrain belief. The resulting terrain belief and confidence are directly provided to the locomotion policy to enable terrain-adaptive locomotion. Simulation experiments demonstrate improved stair-climbing performance and terrain reconstruction accuracy. Real-world experiments further demonstrate the effectiveness of PBF in stair and slope traversal. Ablation studies assess the contributions of the key components of PBF to locomotion performance.
\end{abstract}


\section{INTRODUCTION}

\IEEEPARstart{H}{umanoid} robots have attracted considerable attention as versatile platforms for performing tasks in human-centered environments~\cite{sferrazza2024humanoidbench, zhang2025wococo, liu2025opt2skill, gu2026humanoid}. Operating in such environments requires stable locomotion across diverse terrains, including stairs and slopes~\cite{radosavovic2024real, 11554391, Gu-RSS-24}. However, unlike quadrupedal robots, humanoid robots have a limited support region due to frequent single-support phases, while their relatively high center of mass makes them sensitive to terrain estimation errors and unexpected contacts. Consequently, achieving stable and robust locomotion across diverse terrains remains a significant challenge.

In hazardous environments such as disaster sites, where direct human intervention is difficult~\cite{dedonato2015human, tsagarakis2017walk, negrello2018walk}, smoke, fog, rainfall, and lighting changes can degrade exteroceptive perception~\cite{bijelic2018benchmark, noh2024adaptive}. This motivates proprioceptive locomotion using only onboard sensors, such as inertial measurement units (IMUs) and joint encoders. Recent studies have improved locomotion adaptability by estimating body states, environmental contexts, or privileged terrain information from proprioceptive observation histories~\cite{KumarA-RSS-21, nahrendra2023dreamwaq, Gu-RSS-24}. Although these methods utilize historical observations, they do not explicitly propagate previously estimated terrain geometry into the current robot-centered frame and recursively update it with new estimates. Consequently, the spatial correspondence between successive terrain estimates is not explicitly maintained, limiting the direct reuse of previously estimated terrain information when traversing repetitive structures such as staircases.

\begin{figure}[t!]
    \centering
    \includegraphics[width=0.9\linewidth]{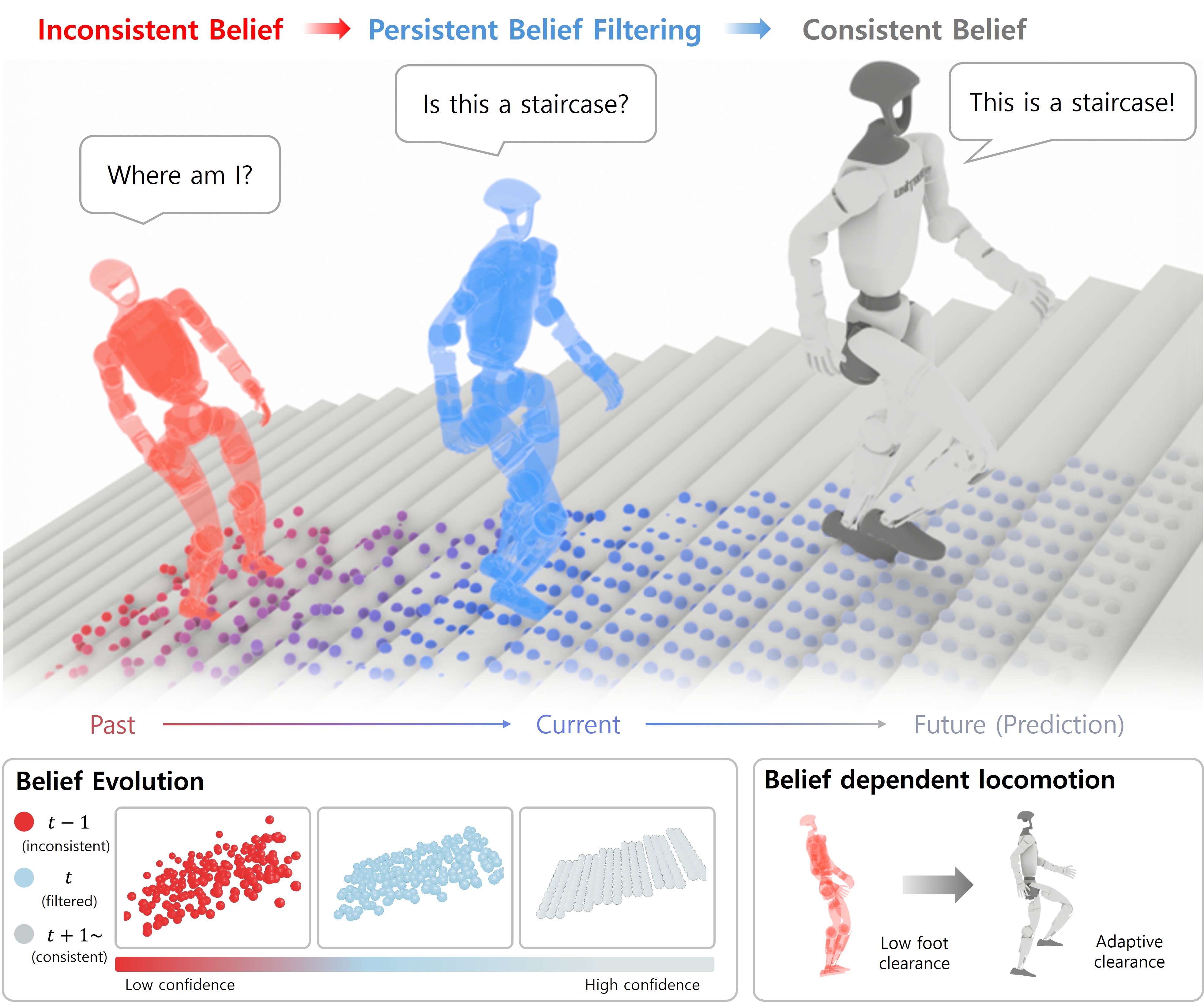}
    \caption{Conceptual overview of Persistent Belief Filtering (PBF). By recursively accumulating terrain information from previous contacts, PBF refines terrain beliefs and their confidence, enabling terrain-adaptive locomotion on repetitive structures such as stairs.}
    \label{fig:overview}
\end{figure}

Inspired by how humans accumulate terrain information through repeated physical interactions when walking without visual feedback, we propose Persistent Belief Filtering (PBF). For instance, an initial contact may not distinguish an isolated elevation change from a continuous staircase, whereas retaining information from subsequent contacts can provide additional cues for terrain estimation. As illustrated in Fig. 1, PBF estimates terrain information from a short proprioceptive history and recursively maintains a persistent terrain belief by spatially aligning previous estimates according to robot motion and integrating them with current estimates. It also estimates confidence based on the temporal shape consistency between the persistent belief and a maintained reference map. The resulting terrain belief and confidence are directly provided to the locomotion policy, enabling the robot to reuse previously estimated terrain information during locomotion.

To evaluate the effectiveness of the proposed method, we assess terrain reconstruction and locomotion performance on structured terrains, including regular staircases and continuous slopes. In particular, we compare the persistent terrain belief of PBF with instantaneous terrain estimates and existing methods to investigate the benefits of accumulating terrain information over time. We further evaluate locomotion performance across varying terrain difficulties. The main contributions of this letter are summarized as follows:

\begin{itemize}
    \item We propose Persistent Belief Filtering (PBF), which explicitly maintains a spatial terrain belief by aligning previously estimated terrain information with the current robot-centered frame and recursively integrating it with new estimates.

    \item We introduce a framework that estimates confidence from the temporal shape consistency of the persistent terrain belief and provides both the belief and confidence to the locomotion policy.

     \item We evaluate terrain reconstruction and locomotion performance on regular staircases and continuous slopes, and conduct ablation studies to assess the contributions of key components of the proposed framework to performance.
\end{itemize}

\section{RELATED WORK}
\label{section:related_work}
\subsection{Learning-based Locomotion Control}
Learning-based control has enabled legged robots to achieve robust locomotion on challenging terrains. Reinforcement learning and sim-to-real transfer have demonstrated successful quadrupedal locomotion on rough terrain~\cite{lee2020learning, miki2022learning, choi2023learning}, at high speeds~\cite{shin2024reinforcement}, and during agile maneuvers~\cite{kim2025high, kang2026agile}. These advances have been extended to humanoid robots. Radosavovic et al.~\cite{radosavovic2024real} demonstrated zero-shot locomotion on Digit using a causal Transformer trained on proprioceptive observation--action histories. Gu et al.~\cite{gu2024humanoid} introduced Humanoid-Gym for sim-to-real humanoid locomotion across different platforms. Radosavovic et al.~\cite{radosavovic2024learning} further extended humanoid locomotion to rough, deformable, and sloped terrains through Transformer pretraining and reinforcement learning fine-tuning. Although these approaches demonstrate robust locomotion, they do not explicitly estimate terrain geometry for policy conditioning, potentially limiting adaptation to structured terrains requiring precise foot placement. This motivates approaches that reconstruct unobserved terrain information from proprioceptive histories.

\subsection{Proprioceptive World Models for Locomotion}

Proprioceptive locomotion requires inferring unobserved robot states and environmental information from observation histories. RMA~\cite{KumarA-RSS-21} estimates latent environmental factors, including mass, friction, and terrain geometry, from recent state--action histories for rapid adaptation. DreamWaQ~\cite{nahrendra2023dreamwaq} estimates body velocity and environmental context from proprioceptive observations to enable quadrupedal locomotion without exteroceptive sensing. However, these approaches do not explicitly maintain spatial terrain beliefs over time.

For humanoid locomotion, Gu et al.~\cite{Gu-RSS-24} proposed Denoising World Model Learning (DWL), which employs a GRU-based encoder--decoder to reconstruct privileged states, including base velocity, contact state, friction, and terrain height maps, from noisy observation histories. Sun et al.~\cite{sun2025learning} introduced World Model Reconstruction (WMR), which reconstructs robot and environmental states for locomotion control. Although these methods leverage observation histories to reconstruct privileged states, they do not explicitly propagate previously reconstructed terrain geometry into the current robot-centered frame for recursive updates. In contrast, PBF maintains a spatially aligned terrain belief, allowing previously estimated terrain information to be integrated with current estimates across successive interactions.

\section{METHOD}
\label{section:method}
\subsection{PBF Framework}
\label{subsection:pbf_framework}

\begin{figure*}[t!]
    \centering
    \includegraphics[width=0.85\linewidth]{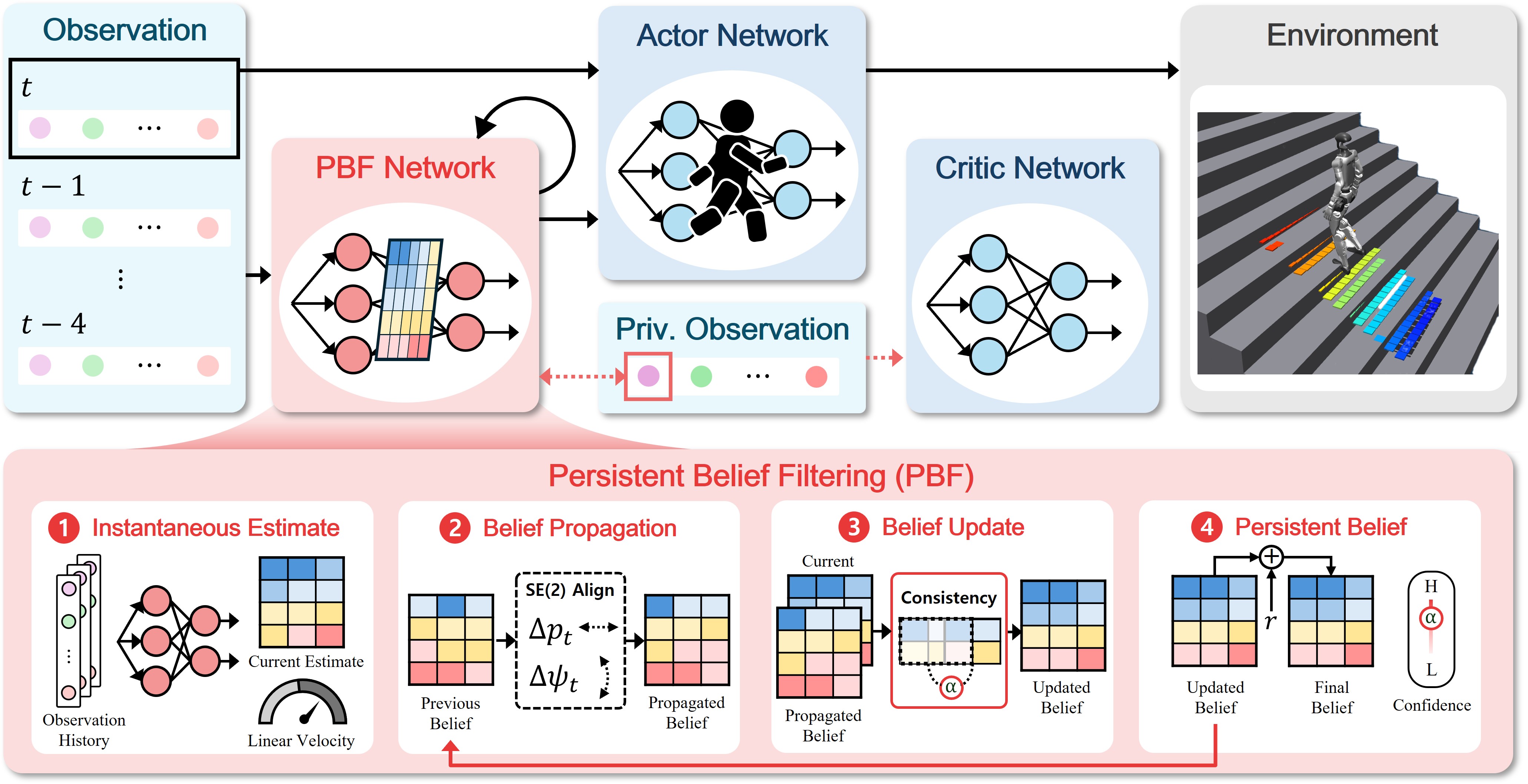}
    \caption{Overview of Persistent Belief Filtering (PBF). Proprioceptive terrain estimates are spatially aligned and recursively integrated into a persistent belief. Scalar confidence is updated based on temporal shape consistency. The belief and confidence are provided to the actor along with proprioception and estimated velocity.}
    \label{fig:overall}
\end{figure*}
As illustrated in Fig.~\ref{fig:overall}, PBF maintains a persistent terrain belief by recursively integrating terrain estimates from short proprioceptive observation histories with previously acquired information. The previous belief is spatially aligned according to robot motion and refined using accumulated proprioceptive evidence through recurrent memory. Confidence is updated based on the temporal shape consistency of the resulting belief, and both are provided to the locomotion policy.

At time step $t$, the proprioceptive observation $\mathbf{o}_t\in\mathbb{R}^{100}$ consists of body angular velocity, projected gravity, velocity commands, joint position offsets and velocities, previous actions, and gait-phase information. An MLP encoder extracts a 128-dimensional feature vector from the most recent $K=5$ observations, while two prediction heads estimate instantaneous terrain heights and body linear velocity:
\begin{subequations}
\label{eq:terrain_estimation}
\begin{align}
    \mathbf{f}_t &= E_{\psi_E}(\mathbf{o}_{t-K+1:t}),\\
    \hat{\mathbf{z}}_t &= T_{\psi_T}(\mathbf{f}_t),\quad
    \hat{\mathbf{v}}_t^b = V_{\psi_V}(\mathbf{f}_t).
\end{align}
\end{subequations}
Here, $\hat{\mathbf{z}}_t \in \mathbb{R}^{187}$ denotes an estimated local terrain height map represented by an $11 \times 17$ robot-centered grid with a spacing of 0.1 m, while $\hat{\mathbf{v}}_t^b \in \mathbb{R}^{3}$ denotes the estimated body linear velocity.

Unlike the instantaneous estimate $\hat{\mathbf{z}}_t$, which depends only on the recent observation history, the persistent belief $\boldsymbol{\mu}_t$ incorporates the motion-aligned previous map and recursively accumulated information. The locomotion policy generates joint actions from the current observation, estimated velocity, persistent belief, and a scalar confidence $c_t$. Ground-truth terrain heights and body velocity are used to supervise the estimator.

The following subsections describe motion alignment, recursive belief updating, temporal consistency-based confidence, and policy training.

\subsection{Recursive Belief Filtering}
\label{subsection:recursive_belief_filtering}
As the robot moves, the same terrain appears at different locations in the robot-centered coordinate frame. Therefore, the previous terrain map must be spatially aligned before being integrated with the current estimate. We compute the planar translation $\Delta\mathbf{p}_t^{xy}$, yaw rotation $\Delta\psi_t$, and vertical displacement $\Delta p_{z,t}$ using the estimated body linear velocity, angular velocity, and projected gravity.

Let $\widetilde{\boldsymbol{\mu}}_t$ denote the recursively fused terrain map used to construct the final persistent belief. The previous fused map is aligned through an $\mathrm{SE}(2)$ transformation and bilinear interpolation:
\begin{subequations}
\begin{align}
    \mathbf{p}_i^- &=
    R(\Delta\psi_t)\mathbf{p}_i
    +\Delta\mathbf{p}_t^{xy},\\
    \widetilde{\mu}_{t,i}^- &=
    \mathcal{I}_{\mathbf{p}_i^-}
    (\widetilde{\boldsymbol{\mu}}_{t-1})
    +\Delta p_{z,t}.
\end{align}
\end{subequations}
Here, $\mathbf{p}_i$ and $\mathbf{p}_i^-$ denote corresponding grid locations in the current and previous yaw-aligned frames, respectively. $\Delta\mathbf{p}_t^{xy}$ is expressed in the previous frame, and $\Delta\psi_t$ denotes the relative yaw rotation. Terrain heights are represented as the robot height minus the terrain height, with $\Delta p_{z,t}$ positive for upward motion. $R$ and $\mathcal{I}$ denote planar rotation and bilinear interpolation, respectively. The same spatial transformation is applied to the previous variance $P_{t-1}$ and validity $V_{t-1}$. Validity indicates whether a grid cell is covered by the previous map.

After spatial alignment, the innovation is defined as the difference between the current instantaneous terrain estimate and the height predicted from the previous map. Since small alignment errors can produce large height discrepancies in regions with rapid terrain elevation changes, PBF approximates the effective uncertainty using local terrain variations and robot displacement. The consistency between the two estimates is then evaluated using the normalized innovation:
\begin{subequations}
\label{eq:innovation}
\begin{align}
    \nu_{t,i} &= \hat{z}_{t,i}-\widetilde{\mu}_{t,i}^-,
    \quad S_{t,i}=P_{t,i}^-+R_{t,i}^{\mathrm{eff}},\\
    R_{t,i}^{\mathrm{eff}}
    &=\sigma_{\mathrm{meas}}^2+
    \|D\widetilde{\mu}_{t,i}^-\|^2
    \sigma_{\mathrm{align}}^2\|\Delta\mathbf{p}_t^{xy}\|^2,\\
    \xi_{t,i} &= \exp\left(-\frac{\nu_{t,i}^2}{2S_{t,i}}\right).
\end{align}
\end{subequations}
Here, $\mathcal{D}$ denotes finite differences between neighboring grid cells, while $\sigma_{\mathrm{meas}}$ and $\sigma_{\mathrm{align}}$ are learned measurement and spatial alignment uncertainty scales, respectively. $S_{t,i}$ is the innovation variance, combining the prior variance and effective measurement uncertainty. The consistency score $\xi_{t,i}$ approaches one when the innovation is small relative to its uncertainty and decreases toward zero otherwise.

To suppress redundant updates under limited robot motion, a motion-dependent weight is introduced. The update gain is then determined by combining spatial validity, estimation consistency, and relative displacement:
\begin{subequations}
\begin{align}
    \mathbf{d}_{t,i}
    &=\Delta\mathbf{p}_t^{xy}
    +\Delta\psi_t[-y_i,\;x_i]^\top,
    \displaybreak[1]\\
    w_{t,i}
    &=1-\exp\left(
    -\frac{\|\mathbf{d}_{t,i}\|^2}{2\Delta^2}
    \right),
    \displaybreak[1]\\
    K_{t,i}
    &=1-\xi_{t,i}V_{t,i}^-
    \left(1-w_{t,i}\frac{P_{t,i}^-}{S_{t,i}}\right).
\end{align}
\end{subequations}
Here, $\Delta$ denotes the grid spacing. The gain uses the current estimate in regions without valid historical coverage and assigns greater weight to it as the discrepancy increases.

The fused terrain map and its approximate variance are recursively updated as
\begin{subequations}
\begin{align}
    \widetilde{\mu}_{t,i}
    &=\widetilde{\mu}_{t,i}^-+K_{t,i}\nu_{t,i},\\
    P_{t,i}
    &=\operatorname{clip}\left(
    (1-K_{t,i})^2P_{t,i}^-
    +K_{t,i}^2R_{t,i}^{\mathrm{eff}},
    P_{\min},P_{\max}\right).
\end{align}
\end{subequations}
The variance is bounded by $P_{\min}=(0.02\,\mathrm{m})^2$ and $P_{\max}=(0.25\,\mathrm{m})^2$, and the validity of the updated grid cells is set to one.

To incorporate proprioceptive information beyond the short observation history, a recurrent memory module maintains accumulated features and produces a bounded refinement of the fused terrain map:
\begin{subequations}
\begin{align}
    \mathbf{h}_t
    &=\mathcal{R}_{\phi}(\mathbf{f}_t,\mathbf{h}_{t-1}),\\
    \boldsymbol{\mu}_t
    &=\widetilde{\boldsymbol{\mu}}_t
    +r_{\max}\mathbf{V}_t^-\odot
    \tanh D_{\phi}(
    \mathbf{h}_t,\hat{\mathbf{z}}_t,
    \widetilde{\boldsymbol{\mu}}_t).
\end{align}
\end{subequations}
Here, $\mathcal{R}_{\phi}$ comprises two coupled GRU cells with 64 and 32 hidden units, respectively, and $\mathcal{D}_{\phi}$ is a context-conditioned decoder with a 128-dimensional hidden representation and a 187-dimensional output. The recurrent module is trained by unrolling complete episode sequences, with $r_{\max}=0.25$~m. The validity mask prevents refinement in regions without previous map coverage. The resulting persistent belief $\boldsymbol{\mu}_t$ is provided to the locomotion policy, while the fused map $\widetilde{\boldsymbol{\mu}}_t$ is propagated for the next recursive update.

\subsection{Confidence Update}
\label{subsection:confidence_update}
PBF recursively updates confidence based on temporal terrain consistency. Rather than comparing instantaneous estimates with the previous belief, it evaluates the shape consistency between the final persistent belief and a temporally maintained reference map. Confidence therefore reflects the consistency of the terrain hypothesis across successive observations, rather than its absolute estimation accuracy.

The previous reference map is aligned with the current frame, and the common height offset between the two maps is removed over valid overlapping cells. This prevents common vertical offsets from being interpreted as changes in terrain shape:
\begin{subequations}
\begin{align}
    \mathbf{b}_t^- &=
    \mathcal{W}_t(\mathbf{b}_{t-1})+\Delta p_{z,t},\\
    \epsilon_t &=
    \frac{\sum_i M_{t,i}(\mu_{t,i}-b_{t,i}^-)}
    {\max(1,\sum_i M_{t,i})},\\
    e_{t,i}^{c} &=
    \left(
    \frac{\mu_{t,i}-b_{t,i}^--\epsilon_t}{s_c}
    \right)^2.
\end{align}
\end{subequations}
where $\mathbf{b}_t$ denotes the reference map, $\mathcal{W}_t$ is the planar alignment operator based on Eq.~(2), $M_{t,i}=\mathbb{1}[V_{t,i}^->0.95]$ is the valid-overlap mask, and $s_c=0.05\,\mathrm{m}$ is the normalization scale. The offset compensation is applied only to confidence evaluation and does not modify the persistent belief.

The scalar confidence provided to the locomotion policy is updated using the mean shape discrepancy within the commanded motion direction. Given the planar velocity command $\mathbf{u}_t^{\mathrm{cmd}}$, the directional region and its mean discrepancy are defined as
\begin{subequations}
\begin{align}
    \Omega_t &=
    \{i:(\mathbf{u}_t^{\mathrm{cmd}})^\top
    \mathbf{p}_i\geq0\},\\
    E_t &=
    \frac{\sum_{i\in\Omega_t}M_{t,i}e_{t,i}^{c}}
    {\max(1,\sum_{i\in\Omega_t}M_{t,i})}.
\end{align}
\end{subequations}
When the planar command is nearly zero, $\Omega_t$ includes the entire grid. An asymmetric update rule is applied so that confidence increases gradually under consistent terrain estimates and decreases rapidly when substantial discrepancies occur:
\begin{equation}
    \begin{aligned}
    c_t=\operatorname{clip}\Big(
    &c_{t-1}
    +\alpha g^+(E_t)(1-c_{t-1})\\
    &-\beta g^-(E_t)c_{t-1},\,0,\,1
    \Big),
    \end{aligned}
    \label{eq:confidence_update}
\end{equation}
where $g^+(e)=\operatorname{clip}(1-e,0,1)$ and $g^-(e)=\operatorname{clip}(e-1,0,1)$ control confidence accumulation and reduction, respectively. The update rates are defined as $\alpha=1-10^{-\Delta t/T_\uparrow}$ and $\beta=1-10^{-\Delta t/T_\downarrow}$, with $T_\uparrow=2.0\,\mathrm{s}$ and $T_\downarrow=0.15\,\mathrm{s}$.

The reference map is updated using an exponential moving average (EMA) with a time constant of $0.3\,\mathrm{s}$, gradually incorporating the final persistent belief. When a new terrain structure causes a discrepancy, confidence decreases, but it can recover as the reference adapts to the consistently observed structure.

\subsection{Training Objectives}
\label{subsection:training_objectives}
The locomotion policy and PBF estimator are trained concurrently using PPO~\cite{schulman2017proximal} and supervised estimation objectives, respectively. The estimator uses privileged terrain heights and body linear velocity as training targets. Both networks are optimized separately, with the estimator outputs detached from PPO gradients. The estimator loss is defined as
\begin{equation}
    \begin{aligned}
    \mathcal{L}_{\mathrm{est}}
    &= \mathcal{L}_{\mathrm{bel}}
    + 2\mathcal{L}_{\mathrm{grad}}
    + \mathcal{L}_{\mathrm{curv}}\\
    &\quad + 0.3\mathcal{L}_{\mathrm{inst}}
    + \mathcal{L}_{\mathrm{vel}}
    + 0.03\mathcal{L}_{\mathrm{unc}}.
    \end{aligned}
\end{equation}

Here, $\mathcal{L}_{\mathrm{bel}}$ and $\mathcal{L}_{\mathrm{inst}}$ are smooth-$L_1$ reconstruction losses between the persistent belief or instantaneous terrain estimate and the ground-truth terrain heights, respectively. $\mathcal{L}_{\mathrm{grad}}$ and $\mathcal{L}_{\mathrm{curv}}$ compare the first- and second-order spatial differences of the estimated and ground-truth terrain to preserve terrain boundaries and curvature. $\mathcal{L}_{\mathrm{vel}}$ is the mean squared error (MSE) between the estimated and ground-truth body linear velocities, while $\mathcal{L}_{\mathrm{unc}}$ uses a Gaussian negative log-likelihood to learn $\sigma_{\mathrm{meas}}$ and $\sigma_{\mathrm{align}}$ from estimation errors.

For policy training, a confidence-dependent clearance reward is incorporated into the PPO reward to encourage terrain-adaptive foot elevation. It penalizes both insufficient clearance over terrain obstacles and unnecessary foot lifting on flat ground, with the penalty strengths modulated by the confidence defined in Sec.~\ref{subsection:confidence_update}:
\begin{equation}
    \begin{aligned}
    r_t^{\mathrm{clear}}
    ={}&-0.6(0.25+0.75c_t)
    \frac{1}{2}\sum_{j=1}^{2}m_{t,j}D_{t,j}^{2}\\
    &-0.25(0.05+0.95c_t)
    \frac{1}{2}\sum_{j=1}^{2}m_{t,j}F_{t,j}X_{t,j}^{2}.
    \end{aligned}
    \label{eq:clearance_reward}
\end{equation}
Here, $D_{t,j}$ measures the clearance deficit between the target foot height, determined by terrain elevation and swing phase, and the actual sole height. $X_{t,j}$ measures excessive foot elevation relative to the target height on flat terrain. The masks $m_{t,j}$ and $F_{t,j}$ indicate valid swing phases and flat-terrain conditions, respectively.

\section{EXPERIMENTS}
\label{section:experiments}

\subsection{Experimental Setup}
\label{subsection:experimental_details}
We use the 29-degree-of-freedom (DoF) Unitree G1 humanoid robot~\cite{unitree} as our experimental platform and compare the proposed PBF with existing proprioceptive locomotion methods and ablation variants that remove key components of PBF. For a fair comparison, all methods use identical terrain settings and PPO hyperparameters. DreamWaQ, DWL, and PBF w/o CCR share the same reward settings, while PBF and the remaining ablation models retain the confidence-conditioned clearance reward. All actors share the same three-layer multilayer perceptron (MLP) architecture with 512, 256, and 128 hidden units. DreamWaQ and DWL retain their original estimation and representation learning architectures, and all methods are evaluated under identical conditions. The comparison methods are described as follows:

\begin{itemize}
    \item \textbf{DreamWaQ}~\cite{nahrendra2023dreamwaq}: A locomotion policy that estimates body linear velocity and latent context through a context-aided estimator and utilizes the context representation learned via next-step observation reconstruction for locomotion control.
    \item \textbf{DWL}~\cite{Gu-RSS-24}: A locomotion policy that learns a latent representation by reconstructing privileged observations through an encoder--decoder architecture and utilizes it for locomotion control.
    \item \textbf{PBF w/o memory}: Removes recursive belief filtering and provides instantaneous terrain estimates to the actor. Confidence is updated using the temporal consistency of instantaneous estimates instead of the persistent belief.
    \item \textbf{PBF w/o confidence}: Removes scalar confidence from the actor input to evaluate the contribution of confidence information to locomotion performance.
    \item \textbf{PBF w/o CCR}: Replaces the Confidence-conditioned Clearance Reward (CCR) with a fixed foot clearance reward to evaluate the contribution of confidence-dependent reward shaping.
\end{itemize}

Each ablation model is trained separately while keeping all other training conditions unchanged.

\begin{table}[t]
    \centering
    \caption{Domain randomization settings used during training.}
    \label{tab:domain_randomization}
    \renewcommand{\arraystretch}{1.1}
    \begin{tabular}{l c}
    \hline
    \textbf{Parameter} & \textbf{Range} \\
    \hline
    Static friction & $[0.6, 1.0]$ \\
    Dynamic friction & $[0.4, 0.8]$ \\
    Torso mass & $\pm 5$ kg \\
    PD gains ($K_p$, $K_d$) & $[0.8, 1.2]\times$ nominal \\
    External perturbation & $\Delta v_{x,y}\in[-1,1]$ m/s \\
    Angular velocity noise & $\pm 0.2$ rad/s \\
    Projected gravity noise & $\pm 0.05$ \\
    Joint position noise & $\pm 0.01$ rad \\
    Joint velocity noise & $\pm 1.5$ rad/s \\
    \hline
    \end{tabular}
\end{table}

All policies are trained in Isaac Lab~\cite{mittal2025isaac} for 30,000 iterations using 4,096 parallel environments. The training environments include diverse terrains, such as flat ground, stairs, and slopes, with a terrain curriculum that progressively increases terrain difficulty. Domain randomization is applied during training to improve locomotion robustness, as summarized in Table~\ref{tab:domain_randomization}. The policies operate at 50~Hz, and the target joint positions are tracked using PD controllers. The trained policies are evaluated in MuJoCo~\cite{todorov2012mujoco} for sim-to-sim transfer. Training is conducted on a workstation equipped with two NVIDIA GeForce RTX 3090 GPUs (24~GB VRAM each), an AMD Ryzen 9 5950X CPU, and 64~GB of RAM.

\subsection{Locomotion Performance}
\label{subsection:locomotion_results}
\begin{figure}[t]
    \centering
    \includegraphics[width=0.9\columnwidth]{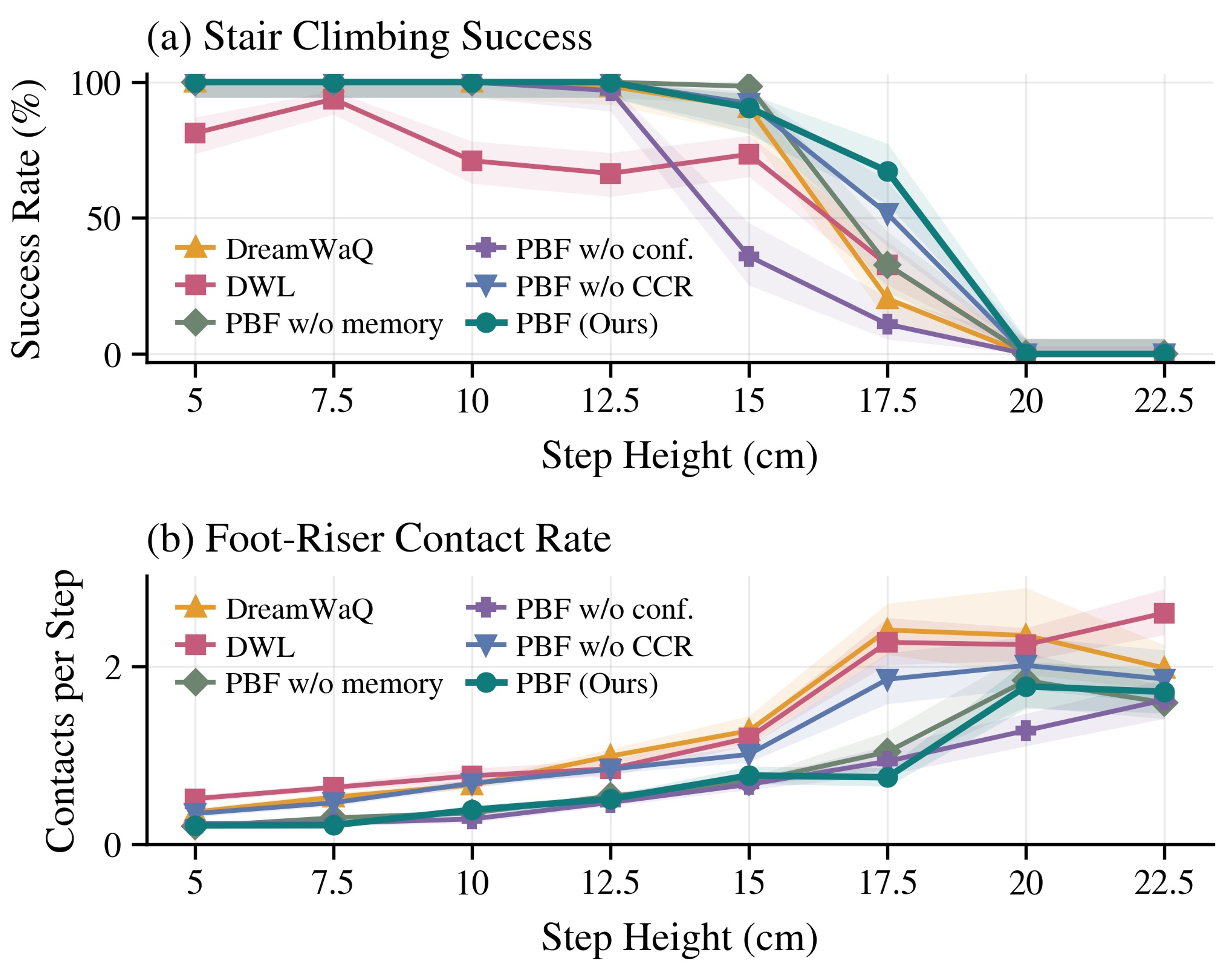}
    \caption{Stair-climbing performance across different stair heights. (a) Success rates of PBF, its three ablation variants, DreamWaQ, and DWL. (b) Mean number of foot contacts with stair risers per climbed step for the same methods. Shaded regions indicate 95\% confidence intervals.
}
    \label{fig:sim2sim_locomotion}
\end{figure}

To evaluate locomotion performance, we conduct stair-climbing experiments in MuJoCo with a forward velocity command of 1.0~m/s. The evaluation course consists of 16 ascending steps with a step depth of 0.25~m, followed by a 3-m landing. Fig.~\ref{fig:sim2sim_locomotion} compares the performance across eight stair heights ranging from 5 to 22.5~cm, with 64 trials using different evaluation random seeds per height. Additionally, we conduct 128 trials with different evaluation random seeds for each method on 17.5-cm stairs to quantitatively compare locomotion performance, as summarized in Table~\ref{tab:sim2sim_locomotion}. A trial is considered successful if the robot reaches the landing without falling or relying on non-foot support and maintains a stable posture and foot contact for at least 0.5~s. Locomotion performance is evaluated in terms of success rate, progress, forward velocity tracking error, riser contact rate, and cost of transport (CoT).

\begin{table*}[t]
\centering
\caption{Stair-climbing performance across methods: success rate, progress, tracking error, riser contacts, and CoT.}
\label{tab:sim2sim_locomotion}
\footnotesize
\setlength{\tabcolsep}{5pt}
\begin{tabular}{lccccc}
\toprule
Method & Success (\%) $\uparrow$ & Progress (\%) $\uparrow$ & $\mathrm{RMSE}_{v_x}$ (m/s) $\downarrow$ & Riser Contact Rate $\downarrow$ & CoT $\downarrow$ \\
\midrule
\textbf{PBF (Ours)} & $\mathbf{71.9}$ & $\mathbf{86.6}$ & $\mathbf{0.498}$ & $\mathbf{0.74}$ & $\mathbf{2.20}$ \\
PBF w/o memory & 38.3 & 68.8 & 0.518 & 0.97 & 2.41 \\
PBF w/o confidence & 10.2 & 50.8 & 0.594 & 0.98 & 2.30 \\
PBF w/o CCR & 53.1 & 75.1 & 0.665 & 1.78 & 2.54 \\
DWL & 32.8 & 66.6 & 0.571 & 2.27 & 2.30 \\
DreamWaQ & 21.9 & 58.9 & 0.813 & 2.39 & 3.89 \\
\bottomrule
\end{tabular}
\end{table*}

Table~\ref{tab:sim2sim_locomotion} and Fig.~\ref{fig:sim2sim_locomotion}(a) compare stair-climbing performance across methods. On 17.5-cm stairs, PBF achieves a success rate of 71.9\%, outperforming PBF w/o memory (38.3\%), DWL (32.8\%), and DreamWaQ (21.9\%). PBF w/o confidence and PBF w/o CCR achieve success rates of 10.2\% and 53.1\%, respectively. PBF achieved the highest progress of 86.6\% and the lowest forward velocity tracking RMSE of 0.498~m/s among all compared methods on stairs. On continuous slopes, PBF and most compared methods achieved a 100\% success rate, showing little difference in locomotion performance.

To evaluate the contributions of PBF's key components to locomotion performance, we compare PBF with its ablation models. On 17.5-cm stairs, PBF achieves a success rate 33.6 percentage points higher than PBF w/o memory, while improving progress from 68.8\% to 86.6\%. This difference is associated with improved terrain estimation through recursive belief filtering. As shown in Table~\ref{tab:sim2sim_reconstruction}, PBF achieves an overall terrain reconstruction RMSE of 44.2~mm, compared with 119.2~mm for PBF w/o memory, while reducing the mean per-step variation from 9.6~mm to 3.9~mm. These results indicate that persistently retaining and updating previously estimated terrain information improves reconstruction accuracy and temporal consistency, potentially contributing to more stable foot movements during stair climbing.

Meanwhile, removing confidence results in the largest performance degradation among the ablation models, reducing the success rate from 71.9\% to 10.2\%. Confidence represents the temporal shape consistency between the persistent belief and a maintained reference map, which the actor uses to condition its locomotion behavior. In contrast, PBF w/o confidence cannot directly utilize this consistency information despite retaining persistent terrain estimation, which may explain its substantial performance degradation on challenging stairs. Furthermore, in 64 trials on a staircase transitioning from 10 to 20~cm at a forward velocity command of 0.9~m/s, PBF achieves a success rate of 90.6\%, outperforming PBF w/o confidence (68.8\%). These results suggest that incorporating confidence into locomotion control improves traversal performance in the stair-height transition.

\begin{figure}[t]
    \centering
    \includegraphics[width=0.9\columnwidth]{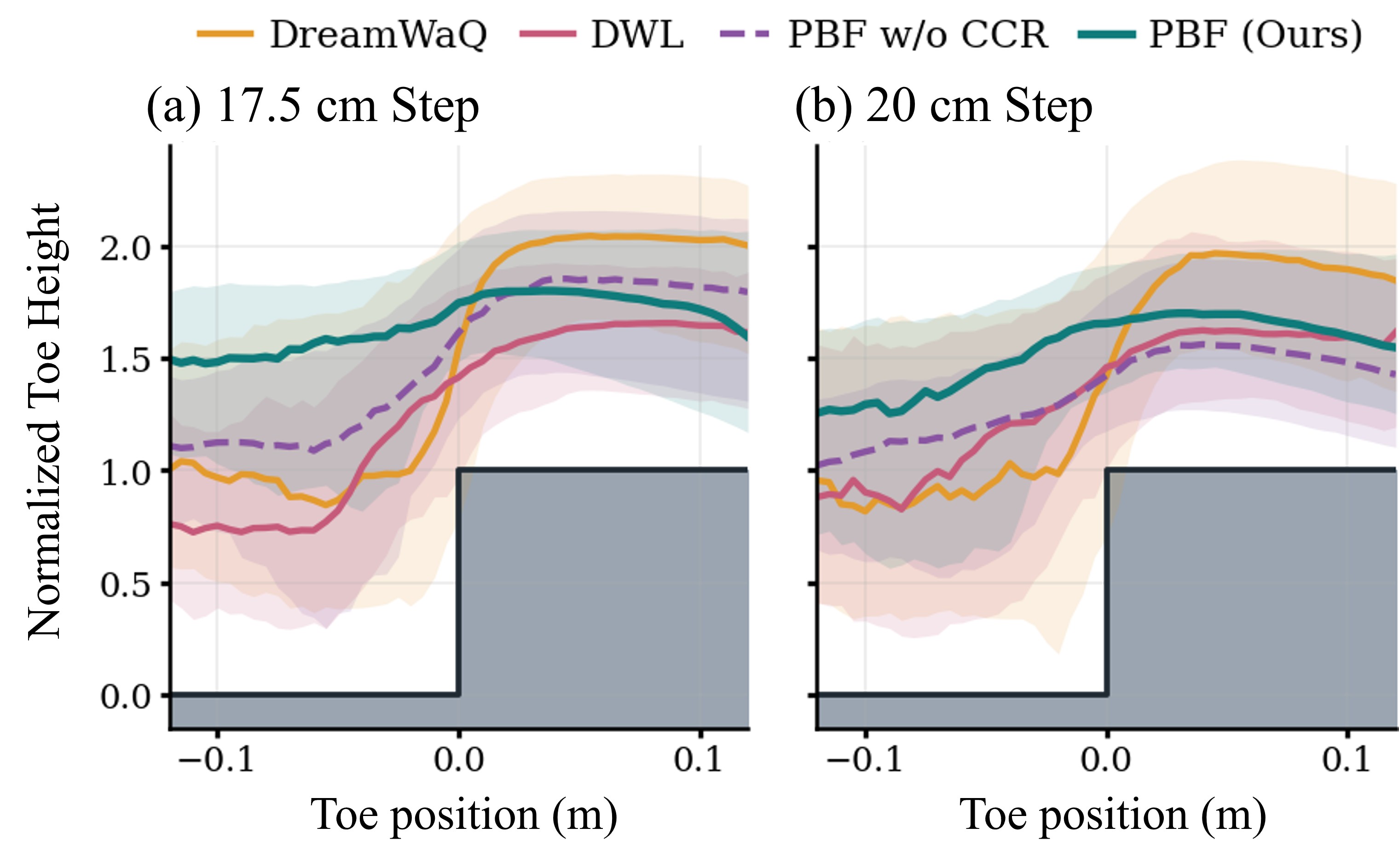}
    \caption{Comparison of toe trajectories across methods near (a) 17.5-cm and (b) 20-cm stairs. Toe position is measured relative to the riser face ($x=0$), and toe height is normalized by the stair height. Lines and shaded regions indicate medians and interquartile ranges, respectively.}
    \label{fig:sim2sim_foot}
\end{figure}

CCR modulates the clearance penalty according to terrain confidence, encouraging terrain-aware foot movements when consistent terrain information is available. As shown in Fig.~\ref{fig:sim2sim_locomotion}(b) and Table~\ref{tab:sim2sim_locomotion}, PBF records fewer riser contacts per climbed step (0.74) than PBF w/o CCR (1.78). Fig.~\ref{fig:sim2sim_foot} shows that PBF elevates its feet before reaching the risers. Toe clearance, measured relative to the upper riser edge at each crossing, increases from 5.1 to 8.6~cm on average across matched crossings on 15--20~cm stairs. Accordingly, the proportion of crossings with toe clearance below 2~cm decreases from 38.5\% to 25.3\%. These results suggest that CCR encourages terrain-adaptive foot elevation and reduces riser contacts. Meanwhile, PBF w/o CCR achieves a higher success rate than the other ablation models despite more frequent riser contacts, suggesting complementary contributions of persistent belief and confidence to locomotion performance.

DWL and DreamWaQ exhibit mean toe clearances of 0.7 and 2.1~cm, respectively, with more frequent riser contacts than PBF. Lifting the feet again and recovering balance after collisions can increase mechanical work while reducing effective forward displacement. By maintaining sufficient toe clearance, PBF can reduce such unnecessary movements, achieving the lowest mean CoT of 2.20 over successful trials.

\subsection{Terrain Reconstruction}
\label{subsection:reconstruction_results}
To evaluate the terrain reconstruction performance of PBF, we compare the estimated terrain height maps with ground-truth (GT) terrain heights. Since PBF and DWL both predict terrain heights on the same $11\times17$ grid, we compute the root mean square error (RMSE) between the estimated and GT heights across the grid cells. We also compare PBF with the separately trained PBF w/o memory to assess the contribution of recursive belief filtering. All methods are evaluated using identical proprioceptive observation trajectories.

\begin{table}[t]
\centering
\caption{Terrain reconstruction accuracy and temporal stability on 5--20~cm stairs (RMSE / mean per-step variation in mm).
)}
\label{tab:sim2sim_reconstruction}
\footnotesize
\setlength{\tabcolsep}{3.0pt}
\begin{tabular}{lccc}
\toprule
Method & 5--10~cm & 12.5--20~cm & All \\
\midrule
\textbf{PBF (Ours)} & $\mathbf{26.8/2.6}$ & $\mathbf{58.0/4.9}$ & $\mathbf{44.2/3.9}$ \\
PBF w/o memory & $69.3/6.5$ & $159.1/12.1$ & $119.2/9.6$ \\
DWL & $216.7/32.1$ & $298.4/47.4$ & $262.0/40.6$ \\
\bottomrule
\end{tabular}
\end{table}

Table~\ref{tab:sim2sim_reconstruction} shows that PBF achieves an overall terrain reconstruction RMSE of 44.2~mm on stairs, compared with 119.2~mm for PBF w/o memory and 262.0~mm for DWL. On $\pm5^\circ - 15^\circ$ slopes, PBF also achieves a lower RMSE of 16.6~mm, compared with 32.4~mm for PBF w/o memory and 121.5~mm for DWL. These results suggest that recursively reusing previously estimated terrain information improves reconstruction accuracy on both stairs and slopes, while the corresponding benefits in locomotion performance are more pronounced on stairs with discontinuous height changes.

\begin{figure}[t]
    \centering
    \includegraphics[width=0.85\columnwidth]{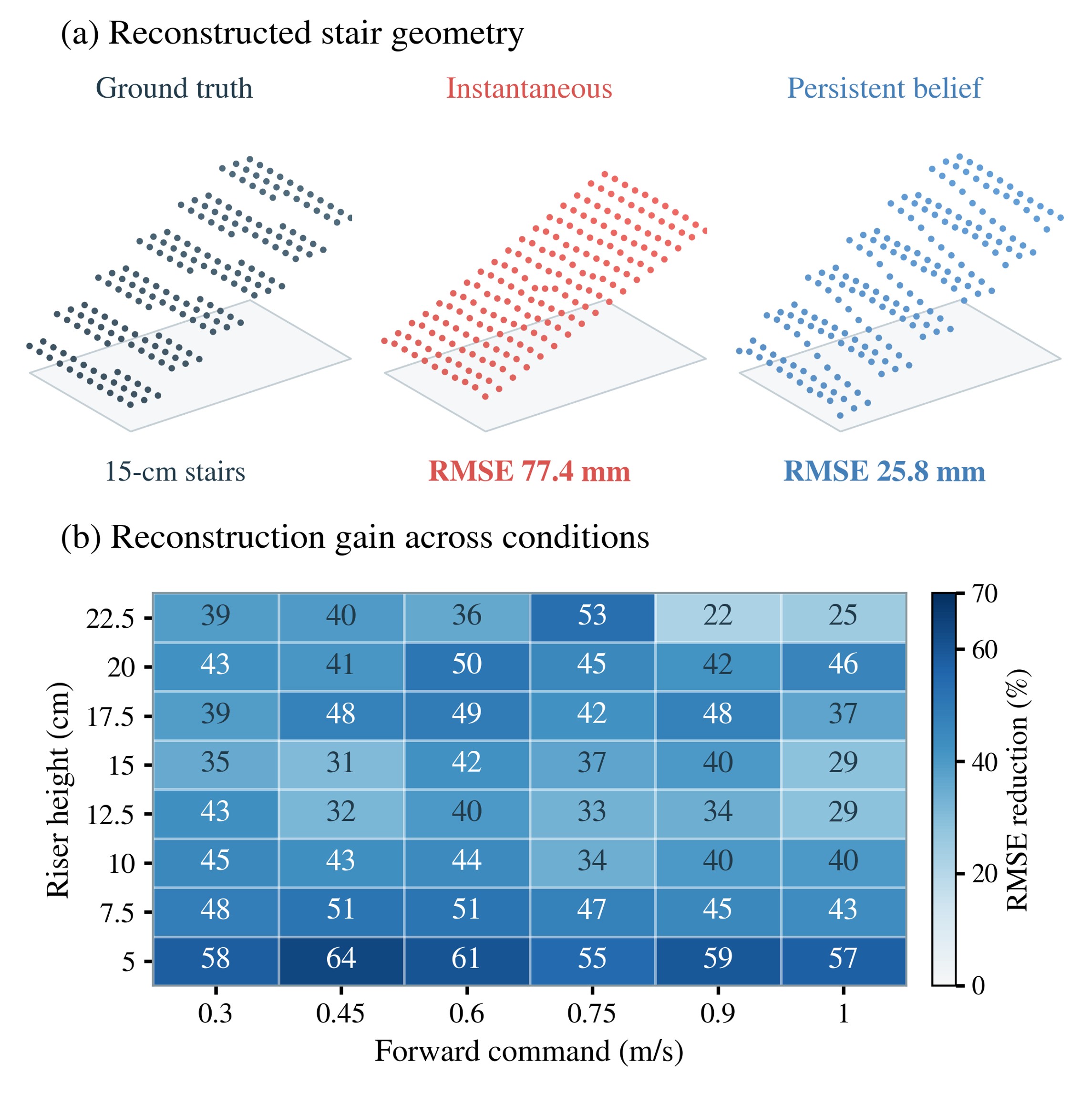}  
    \caption{Terrain reconstruction of PBF. (a) Ground-truth terrain, instantaneous estimate, and persistent belief. (b) Whole-map RMSE reduction relative to the instantaneous estimate across stair heights and velocity commands.}
    \label{fig:sim2sim_reconstruction}
\end{figure}
Fig.~\ref{fig:sim2sim_reconstruction}(a) illustrates the reconstructed terrain geometry during traversal of 15-cm stairs under a forward velocity command of 0.6~m/s. The instantaneous estimate captures the overall elevation change but fails to clearly distinguish height discontinuities between adjacent steps. In contrast, the persistent belief more accurately reconstructs the flat treads and abrupt elevation changes, reducing the RMSE from 77.4~mm to 25.8~mm. This suggests that recursively integrating previously estimated terrain information helps preserve the geometric structure of repetitive terrain.

Fig.~\ref{fig:sim2sim_reconstruction}(b) compares the instantaneous estimate and persistent belief within the same PBF model across eight stair heights and six forward velocity commands, with four evaluation seeds per condition. The persistent belief reduces the RMSE from 88.06~mm to 52.01~mm, achieving lower RMSE in all 48 conditions with a mean condition-wise reduction of 42.86\%. The mean error reduction reaches 59.0\% on 5-cm stairs and remains above 40\% on 17.5--20~cm stairs. These results demonstrate that recursive belief filtering consistently improves terrain reconstruction accuracy across varying terrain and velocity conditions.

\subsection{Confidence Analysis}
\label{subsection:confidence}
\begin{figure}
    \centering
    \includegraphics[width=0.85\linewidth]{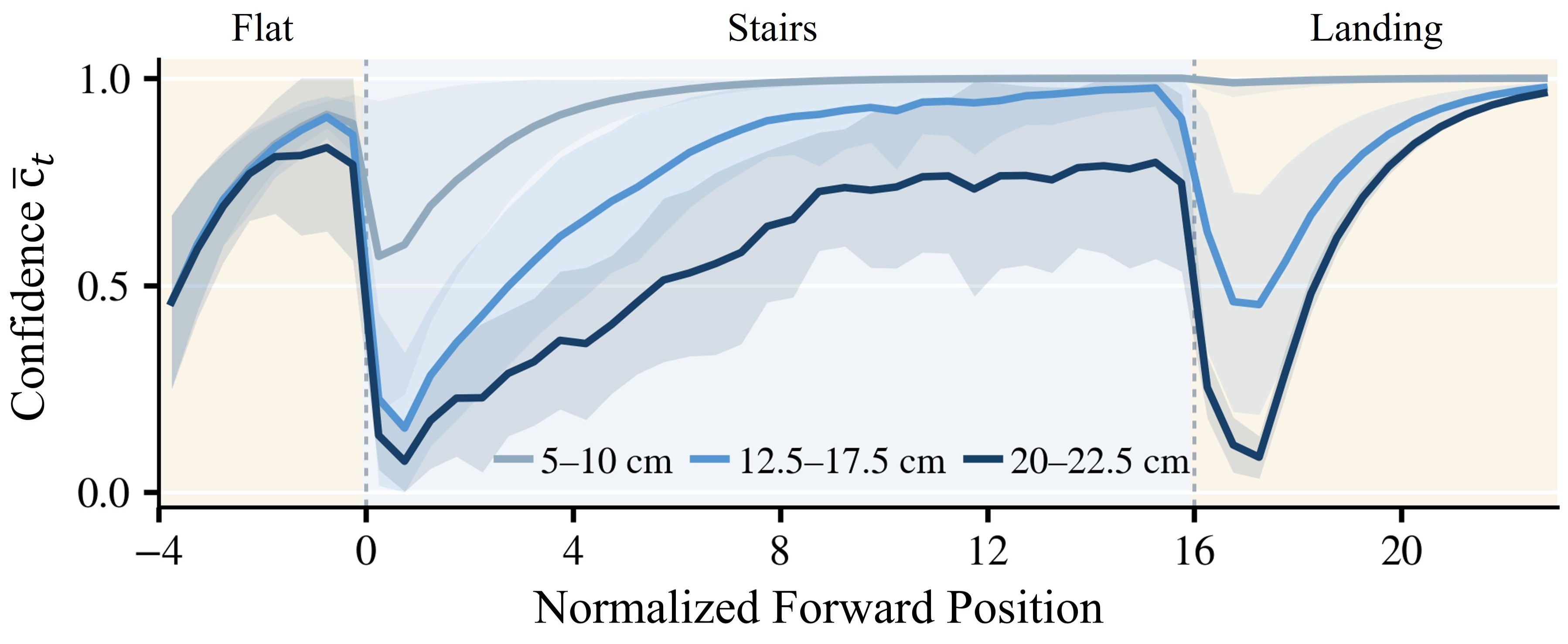}
    \caption{Actor confidence across stair heights at a forward velocity command of 0.9~m/s. Torso position relative to the first riser is normalized by step depth. Lines and shaded regions indicate means and standard deviations, respectively.}
    \label{fig:confidence_analysis}
\end{figure}
Fig.~\ref{fig:confidence_analysis} illustrates the variation in actor confidence during stair climbing. Confidence decreases upon entering the staircase, with larger reductions observed on higher stairs. On 20--22.5~cm stairs, the mean confidence decreases from approximately 0.8 before stair entry to 0.075 shortly after entry and subsequently recovers to 0.75--0.80 during the latter stages of stair traversal. Similar reductions and recoveries occur during the transition to the landing. These results indicate that confidence decreases when terrain changes introduce discrepancies between the persistent belief and reference map, and recovers as the reference map adapts to the observed terrain structure. This confidence update enables the actor to condition its locomotion behavior on the temporal consistency of the persistent belief.

\subsection{Real-World Evaluation}
\label{subsection:real_results}
\begin{figure*}
    \centering
    \includegraphics[width=0.85\linewidth]{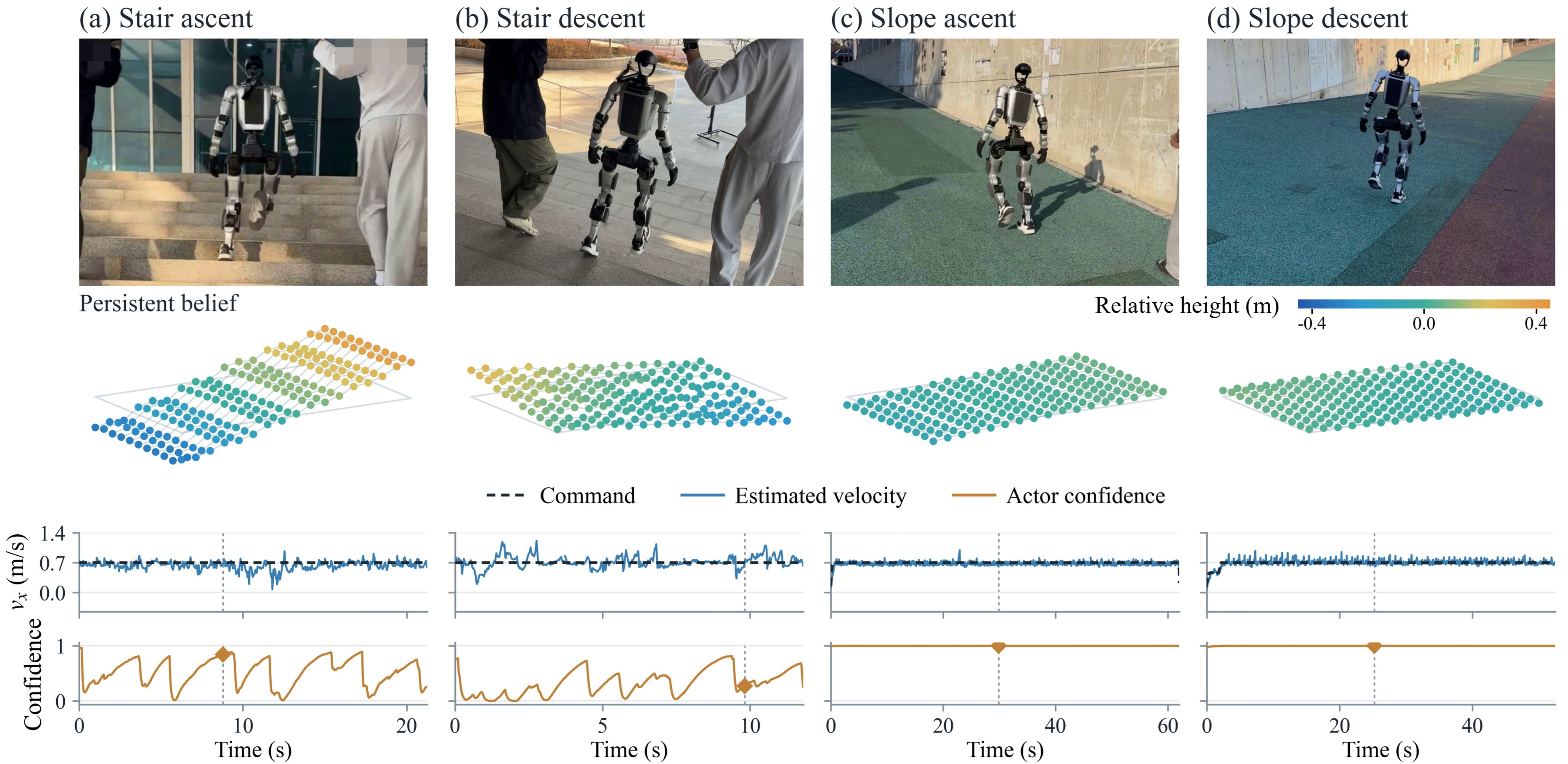}
    \caption{Real-world locomotion experiments on the Unitree G1. (a) Stair ascent, (b) stair descent, (c) slope ascent, and (d) slope descent. Each panel shows a representative robot image, the persistent terrain belief, commanded and estimated forward velocities, and actor confidence.}
    \label{fig:real_world}
\end{figure*}

To validate the real-world applicability of the proposed PBF, we conduct stair and slope traversal experiments using the Unitree G1 humanoid robot, as shown in Fig.~\ref{fig:real_world}. The experimental environments consist of a staircase with 28 steps approximately 13~cm high and slopes of 7--8$^\circ$, with a forward velocity command of approximately 0.7~m/s. PBF successfully completes all seven trials each for stair ascent and descent. The RMSE between the estimated and commanded forward velocities is 0.192~m/s and 0.180~m/s during stair ascent and descent, respectively, with lower values of 0.041~m/s and 0.049~m/s on slopes. Furthermore, the median onboard policy inference time is 5.59~ms, demonstrating its computational feasibility for real-time control.

During real-world stair traversal, confidence exhibits repeated rapid decreases followed by gradual recoveries, reflecting changes in the temporal shape consistency of the persistent belief. On slopes with continuous terrain geometry, confidence remains close to one owing to the high consistency between terrain estimates. These results demonstrate that confidence is dynamically updated according to terrain consistency during real-world locomotion. The experiments demonstrate that PBF enables stable proprioceptive locomotion on real-world structured terrains.

\section{CONCLUSIONS}
\label{section:conclusion}
This paper presented Persistent Belief Filtering (PBF) for humanoid locomotion on structured terrain without exteroceptive sensing. PBF maintains a persistent terrain belief by aligning previous terrain estimates with robot motion and recursively integrating them with current estimates, while updating confidence based on the temporal shape consistency of the belief. Simulation results demonstrate improved stair-climbing performance and terrain reconstruction accuracy, with ablation studies supporting the contributions of recursive belief filtering and confidence. Real-world experiments validate the applicability of PBF to proprioceptive locomotion on stairs and slopes. However, inaccurate terrain information may accumulate through recursive belief updates on novel, non-repetitive terrains, resulting in beliefs that deviate from the actual terrain. Future work will integrate visual information into PBF to improve terrain estimation on novel terrains and extend robust locomotion to diverse unstructured environments.













\bibliographystyle{ieeetr}

\end{document}